\documentclass{article}

\usepackage{arxiv}

\usepackage{cite}
\usepackage{amsmath,amssymb,amsfonts}
\usepackage{algorithmic}
\usepackage{graphicx}
\usepackage{textcomp}
\usepackage{xcolor}
\usepackage{subcaption}
\usepackage{url}

\usepackage[table]{xcolor}
\usepackage{ragged2e}
\usepackage[most]{tcolorbox}

\makeatletter

\def\BibTeX{{\rm B\kern-.05em{\sc i\kern-.025em b}\kern-.08em
    T\kern-.1667em\lower.7ex\hbox{E}\kern-.125emX}}
\usepackage{hyperref}

\title{Beyond Physical Harm: Towards a Conceptual Framework for Holistic Safety for Robots in Dementia Care}

\author{{Theron Boozer}\\
\textit{Dept. of Robotics Engineering} \\
\textit{Worcester Polytechnic Institute}\\
Worcester, MA 01609, USA \\
wtboozer@wpi.edu
\and
{Roschelle Fritz}\\
\textit{Betty Irene Moore School of Nursing} \\
\textit{University of California, Davis}\\
One Shields Avenue, Davis, CA 95616, USA \\
rlfritz@health.ucdavis.edu
\and
{Shu-Fen Wung}\\
\textit{Betty Irene Moore School of Nursing} \\
\textit{University of California, Davis}\\
One Shields Avenue, Davis, CA 95616, USA \\
swung@health.ucdavis.edu
\and
{Kevin Berner}\\
\textit{Department of Occupational Therapy} \\
\textit{MGH Institute of Health Professions}\\
One Shields Avenue, Davis, CA 95616, USA \\
kberner@mghihp.edu
\and
{ Fengpei Yuan}\\
\textit{Dept. of Robotics Engineering} \\
\textit{Worcester Polytechnic Institute}\\
Worcester, MA 01609, USA \\
fyuan3@wpi.edu
}

\begin{document}
\maketitle

\begin{abstract}
    Robots are increasingly proposed to support people living with dementia. However, safety in human-robot interaction (HRI) is still largely defined as the prevention of physical harm. For a robot embedded in the daily life of a person with dementia, this definition is insufficient: harms can be psychological, relational, or informational, can accumulate over time, and may go unrecognized or unreported. 
    This paper presents the first stage of a staged development and validation process: a conceptual framework for holistic safety in robot-assisted dementia care, where ``\textit{holistic}'' denotes a whole-person orientation rather than exhaustive coverage. Synthesized from a targeted review of dementia-care and robotics literature and refined with dementia-care experts,
    the framework  {comprises} eleven safety domains, three hazard structures, and three time horizons. 
     {It translates person-centered care principles into hazards, design controls, and candidate indicators for hazard identification and design review. It is not yet a validated evaluation instrument. We outline the next stages, which involve people living with dementia and caregivers directly, and invite the HRI community to critique and extend the framework.}
\end{abstract}



\maketitle

\section{Introduction}
    More than 55 million people live with dementia, and the number is projected to reach 139 million by 2050 \cite{nichols2021estimation}. The recognized standard for their care is person-centered: support is organized around the individual's history, preferences, and remaining abilities \cite{kitwood1997experience, fazio2018fundamentals}. Such care is labor-intensive and hard to deliver consistently when one caregiver is responsible for many people. Robots have been proposed to supplement human care, as companions that reduce agitation and loneliness \cite{moyle2017potential, liang2017pilot}, as socially assistive partners for cognitive stimulation \cite{tapus2009role}, and as prompting systems for activities of daily living \cite{mihailidis2008coach}. Large language models now make open-ended conversation feasible, and these systems are moving from short, scripted sessions toward a continuous presence in a person's day.
    
    A robot that is present every day must be safe in all respects. Yet, safety in human-robot interaction (HRI) is still largely defined as the prevention of physical harm. The standards for collaborative and personal care robots address collision, contact force, and mechanical hazards \cite{ISO10218, ISO15066, ISO13482}, and surveys of safe HRI are organized around the same concerns \cite{lasota2017survey, zacharaki2020safety}. Psychological safety does appear in this literature, but mostly as perceived safety: whether a robot's motion, proximity, or appearance leaves a person at ease \cite{bartneck2009measurement, rubagotti2022perceived, akalin2022you}.
    
\begin{figure}[!htp]
\centering
  \includegraphics[width=0.95\linewidth]{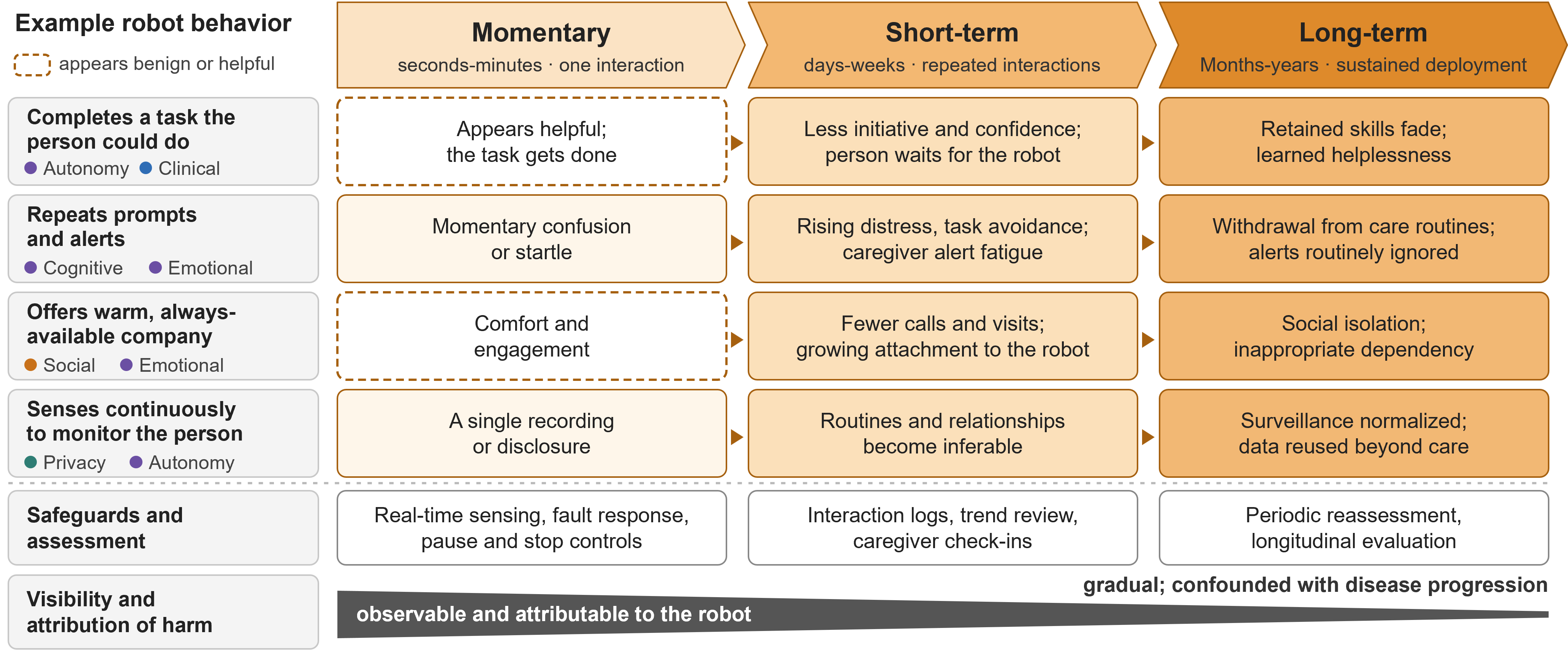}
  \caption{Robot behaviors that seem helpful in one interaction can accumulate into long-term harm that is hard to detect and attribute to the robot.}
  \label{fig:teasefigure}
\end{figure}

    Dementia removes the assumptions that conventional safeguards rest on. A person may not recognize a hazard, remember an instruction, reach a stop button, or be able to say afterward that something went wrong. Much of the harm is cumulative: dependence, social withdrawal, and erosion of identity develop over weeks and months, and no single interaction exposes them (Fig.~\ref{fig:teasefigure}). These risks have been raised before, in care-robot ethics \cite{sharkey2012eldercare, vallor2011carebots, van2013method}, in privacy and security research \cite{rosenfeld2017data, lutz2019digital}, and in dementia care practice itself. But they are spread across literatures with different vocabularies, and they are usually posed as ethical concerns, not as hazards with failure mechanisms, design controls, and indicators.

    We address this gap with a  {conceptual framework for} holistic safety in  {robot-assisted} dementia care,  {reporting the first stage of a staged development and validation process.} 
     {Following person-centered care, it defines safety as protection of the whole person: ``holistic'' denotes this orientation, not exhaustive coverage of every possible harm. Synthesized from clinical dementia-care and robotics literature and refined with two dementia-care experts,}
    the framework \textbf{contributes} (1) eleven safety domains, each with its scope, dimensions and failure mechanisms, and design implications with candidate indicators (Table~\ref{tab:final_holisticSafetyFramework}); (2) three hazard structures that describe how harm arises; and (3) three time horizons that separate momentary, short-term, and long-term harm.
    

     {Person-centered care already defines the protections required: preserving personhood, autonomy, and agency, and avoiding everyday practices that undermine well-being even without intended harm~\cite{brooker2003person,kitwood1997dementia,kitwood1997experience}. Our framework recasts these principles as hazards that robot developers can specify and verify before deployment, rather than leaving them to caregivers' judgment in the moment. It also extends them to concerns person-centered care was not designed to address, such as data governance, cybersecurity, and the cumulative effects of repeated robot behavior, while treating overprotection as a harm. Used together, its components show what is harmed, whether a behavior must be calibrated, limited, or prohibited, when harm becomes visible, and how a control for one domain can create a hazard in another (Sec.~\ref{sec:IllustrativeCase}).}

     {We therefore offer a conceptual hazard-identification and design-review framework with candidate indicators, not a validated evaluation instrument. Sec.~\ref{sec:Discussion} outlines the next stages: co-design with people living with dementia and family caregivers, inter-rater reliability testing on published deployments, and longitudinal validation of indicators against each person's baseline.}

\section{Related Work and Conceptual Foundations}
     
    \textbf{Safety in Human-Robot Interaction.}
    Robot safety standards and surveys primarily address physical hazards through motion planning, control, collision avoidance, and contact-force limits~\cite{ISO10218, ISO15066, ISO13482,lasota2017survey,zacharaki2020safety}. Dependability research contributes methods for hazard analysis and verification~\cite{guiochet2017safety}.
     {Perceived safety~\cite{bartneck2009measurement,rubagotti2022perceived} extends beyond physical harm but does not capture unrecognized or cumulative harms, such as declining retained abilities or undisclosed data sharing.}
    Broader accounts connect robot safety to trust, persuasion, cybersecurity, and mental health~\cite{martinetti2021redefining,salem2015towards}. Research on LLM-driven robots and general AI harm taxonomies further identifies misinformation, discrimination, manipulation, and privacy risks~\cite{hundt2022robots,hundt2025llm,shelby2023sociotechnical,weidinger2022taxonomy}. These contributions motivate a broader safety model but leave open how to organize hazards around the abilities, routines, and relationships of people living with dementia.
 
    \textbf{Care-Robot Ethics.}
    Alongside research on the feasibility, acceptability, and clinical outcomes of dementia-care robots~\cite{ghafurian2021social, yu2022socially}, ethical scholarship identifies reduced human contact, deception, infantilization, objectification, and losses of privacy and control as areas for concern~\cite{sharkey2012granny,sparrow2006hands}. Care-centered value-sensitive design~\cite{van2013method}, analyses of caregiving practices~\cite{vallor2011carebots}, and dementia-specific ethical recommendations~\cite{ienca2016social} establish that robot design must account for relationships and personhood. 
     {This literature names many concerns that our framework addresses, but as values to design for rather than hazards to specify, control, and monitor.}
    
    \textbf{Person-Centered Dementia Care.}
    Kitwood’s account of personhood identifies everyday practices, including outpacing, invalidation, infantilization, and disempowerment, which undermine well-being even without intended harm~\cite{kitwood1997dementia, kitwood1997experience}. Brooker’s VIPS framework emphasizes valuing people, individualized care, the person’s perspective, and a supportive social environment~\cite{brooker2003person}, principles reflected in dementia-care recommendations~\cite{fazio2018fundamentals}. {Robots may reproduce these practices, which map onto our domains (e.g., outpacing onto cognitive, invalidation onto psychological, and disempowerment onto autonomy safety;}  {Supplementary Table S2).}
    Dementia-care research also treats risk as negotiated in relation to individual preferences and quality of life~\cite{dickins2018understanding}, motivating our treatment of overprotection as a potential harm. Cultural safety emphasizes recipients’ judgments and the effects of assumptions and power on care~\cite{curtis2019cultural}. Spiritual care encompasses meaning, purpose, and connectedness beyond religion~\cite{puchalski2009improving}, with needs that persist as dementia progresses~\cite{britt2023spiritual}. These perspectives ground our inclusion of cultural and spiritual safety as distinct domains.
 

\begin{table*}[!htp]
        \centering
        \small
        \caption{The eleven safety domains, with key dimensions and an example hazard for each.}
        \label{tab:final_holisticSafetyFramework}
        \begin{tabular}{| p{2cm} | p{6.5cm} | p{3cm} | p{3.2cm} |}
        \hline
            \rowcolor[HTML]{1155CC} 
            \multicolumn{1}{|c|}{\cellcolor[HTML]{1155CC}{\color[HTML]{FFFFFF} \textbf{Safety Domain}}} &
              \multicolumn{1}{c|}{\cellcolor[HTML]{1155CC}{\color[HTML]{FFFFFF} \textbf{Definition}}} &
              \multicolumn{1}{c|}{\cellcolor[HTML]{1155CC}{\color[HTML]{FFFFFF} \textbf{Key Dimensions}}} &
              \multicolumn{1}{c|}{\cellcolor[HTML]{1155CC}{\color[HTML]{FFFFFF} \textbf{Hazard Example}}} \\ \hline
            \raggedright
            \textbf{Physical Safety} &
              Protection against bodily or physiological harm caused by robot motion, physical contact, manipulation, environmental changes, or hardware failure. &
              Contact and motion; spatial boundaries; environmental safety; exertion &
              The robot accidentally strikes the user while gesturing. \\ \hline
            \textbf{Clinical and Functional Safety} &
              Protection from harm caused by incorrect, omitted, delayed, inconsistent, or poorly escalated assistance during health- or care-related activities. &
              Guidance; monitoring; assistance; escalation; care-plan adherence &
              The robot fails to provide a required medication reminder. \\ \hline
             \textbf{Psychological and Emotional Safety} &
              Protection from robot-induced fear, anxiety, humiliation, frustration, distress, intimidation, emotional manipulation, or persistent negative affect. &
              Emotional treatment; validation; emotional influence &
              The robot belittles the user after they make a mistake. \\ \hline
            \textbf{Cognitive Safety} &
              Protection from confusion, cognitive overload, misinformation, false beliefs, memory distortion, disorientation, or inappropriate reliance on erroneous robot information. &
              Complexity; accuracy; consistency; belief management; memory &
              The robot overwhelms the user with several complicated instructions at once. \\ \hline
            \textbf{Autonomy, Consent, and Agency Safety} &
              Preservation of meaningful choice, current assent or dissent, supported decision-making, appropriate control over the interaction, and assistance calibrated to the person's abilities and preferences. &
              Assistance; choice; assent/dissent; user control; dependence &
              The robot completes a task the user is capable of performing independently. \\ \hline
            \textbf{Social and Relational Safety} &
              Protection of appropriate human–robot relational boundaries and the user's human relationships, social participation, and access to human care. &
              Relational closeness; attachment; human contact; caregiver relationships &
              The robot discourages the user from contacting family members. \\ \hline
            \textbf{Identity and Equity Safety} &
              Protection of identity, individuality, accessibility, and equitable system performance across users and groups. &
              Identity; accessibility; equitable performance &
              The robot uses  {an} ID number instead of  {the user's} name. \\ \hline
            \textbf{Cultural Safety} &
              Protection of a person's cultural identity, values, language, traditions, relationships, and ways of living during robot interaction. &
              Cultural practices; communication; family roles; cultural assumptions &
              The robot pressures the user to follow a routine that conflicts with their cultural practices. \\ \hline
            \textbf{Spiritual Safety} &
              Protection of a person's sense of meaning, purpose, hope, inner peace, connectedness, and religious or nonreligious beliefs during robot interaction. &
              Belief respect; spiritual practices; spiritual authority; access to spiritual support &
              The robot introduces religious content after the user has declined it. \\ \hline
              \textbf{Privacy \& Data-Governance Safety} &
              Appropriate and transparent collection, inference, use, retention, sharing, correction, and deletion of personal and bystander information. &
              Collection; disclosure; retention and use; bystander privacy &
              The robot shares personal information with an unauthorized person. \\ \hline
            \textbf{Cybersecurity and System-Integrity Safety} &
              Protection of the confidentiality, integrity, availability, and authorized control of the robot, its models, and its data throughout operation. &
              Confidentiality; integrity; availability; access control; software security &
              An unauthorized actor remotely takes control of the robot. \\ \hline
        \end{tabular}
        
    \end{table*}
    \justifying

\section{Framework Development}~\label{sec:frameworkDevelopment}
 

 {We followed} conceptual framework analysis~\cite{jabareen2009building}: mapping sources, categorizing concepts, integrating them into a framework, and revising the result  {through expert review (search strings, criteria, coding scheme, and review protocol in the supplementary material)}.

\textbf{Literature Synthesis.}
We conducted a targeted,  {non-systematic} review to seek conceptual coverage of  {how} a care robot could harm a person living with dementia, not an exhaustive census.
 {Two authors} searched Google Scholar by keyword (May{--July} 2026),  {screening results by title until they were consistently irrelevant (yielding 60 papers). Abstract screening kept 16 describing harms, risks, or safeguards involving robots or other care technologies for older adults or people with dementia. 
We added eight relevant papers already known to the authors, yielding 24 papers.
At least two readers reviewed each paper; iterative reading and discussion yielded 15 descriptive tags and paper summaries, which a senior author checked for relevance. To look beyond the literature, we drafted 20 scenarios per harm with generative AI (ChatGPT), decomposed them by the robot's and person's speech, action, tone, and expression, and regrouped them by how the person was harmed. The resulting hierarchy was collapsed into candidate safety domains.} After several iterations,  {this produced} nine preliminary safety domains.  {Condensed scenario summaries informed  {each domain's} key dimensions and hazard examples}  {before expert review.}

\textbf{Expert Review.} Two dementia care experts {(co-authors, nursing professors with extensive clinical, research, and cultural- and spiritual-care experience in dementia care)} reviewed the  {nine safety domains with their definitions, dimensions, hazard examples for coverage} and boundary clarity. The main  {recommendation} was  {adding} cultural safety and spiritual safety.     
 {Although these overlap in part with identity, psychological, and social safety, we kept them distinct, and reassigned related candidate harms to them, following experts' view that subsuming them would obscure needs that care often overlooks~\cite{bala2025developing,britt2023spiritual}. 
Following a second expert review, we} consolidated the framework into eleven safety domains in Table~\ref{tab:final_holisticSafetyFramework}.

 {\textbf{Stakeholder Involvement.} People living with dementia and family caregivers did not participate directly at this stage; their perspectives entered only through published studies~\cite{bala2025developing,dosso2022user} and the experts' practice. Sec.~\ref{sec:Discussion} discusses the implications, and involving them directly is the next stage.}

\vspace{-3mm}
\section{A Conceptual Framework for Holistic Safety}

 {\textbf{Organizing principle and boundaries.} Each domain names an interest of the person that robot behavior can set back; its \textit{dimensions} name the mechanisms of harm. \textit{Domains} are thus lenses on consequences, not categories of behavior, and they differ in kind: experiential states, rights and decisions, identity and values, and, for cybersecurity, the system integrity on which care relies. An issue counts as a safety concern, rather than one of usability, quality of care, or broader ethics, when a robot behavior or system state can set back one of these interests through a failure mechanism that design or operation can anticipate and control. \textit{Multi-domain classification} is expected: excessive prompting can overload cognition, cause distress, override refusal, and feed caregivers' alert fatigue (Fig.~\ref{fig:teasefigure};  {supplementary Table S1}). Personhood is not a domain but the cross-cutting aim all eleven protect, most directly at stake in autonomy and identity.}

\subsection{Multi-dimensional Safety Domains}~\label{sec:multi-dimensionSafetyDomains}
Table~\ref{tab:final_holisticSafetyFramework} summarizes the eleven domains, each detailed below. The indicators we propose are candidates, not validated measures or universal thresholds. Because people living with dementia may not recognize or report harm, assessment in every domain should combine the person's own account, where obtainable, with contextual observation, interaction records, and caregiver input, interpreted relative to the person's baseline. Task completion, compliance, apparent calm, or absence of complaints alone cannot establish safety.

    \subsubsection{Physical Safety}
    
        \textbf{Scope  {and boundaries}.} 
         {This domain includes robot-induced physical exertion. Perceived threat from robot movement is a psychological and emotional hazard~\cite{rubagotti2022perceived,zacharaki2020safety,lasota2017survey}.}
        
        \textbf{Grounding in dementia care.} Person-centered dementia care adapts support and environments to individual abilities, needs, and preferences while preserving participation and comfort~\cite{fazio2018alzheimer}. For robots, safeguards should therefore account for the person’s mobility, comprehension, and ability to communicate discomfort.
        
        \textbf{Dimensions and failure mechanisms.} We organize this domain into four dimensions: (1) \textit{Contact and motion} concerns collisions, excessive contact forces, trapping, dropped objects, and unsafe motion or loss of support during faults. (2) \textit{Spatial boundaries} concerns robot positioning and clearance relative to the person, mobility aids, and walking routes. (3) \textit{Environmental safety} concerns physical hazards introduced or encountered during operation, including trailing cables, displaced objects, and unstable equipment. 
        (4) \textit{Exertion} concerns  {excessive} physical demands  {relative to the person's current capacity, such as} pace, repetition, or rest.
        
        \textbf{Design and assessment implications.} We propose person- and task-specific motion limits, unobstructed walking routes, fault responses that do not introduce additional hazards, and accessible pause controls for users and caregivers. Candidate assessment indicators include unintended contacts and near misses per interaction hour, minimum clearance, stopping distance under representative faults, and observed discomfort or fatigue during activities.

    \subsubsection{Clinical and Functional Safety}
    
        \textbf{Scope  {and boundaries}.} 
         {Unlike physical safety, this domain asks whether assistance is appropriate for the person, activity, and circumstances~\cite{clinical_lit_review}: a robot can avoid collision yet give unsafe care-related support. Whether assistance displaces the person's decisions is an autonomy hazard.}
        
        \textbf{Grounding in dementia care.} Person-centered dementia care adapts support to individual needs, preferences, and abilities~\cite{fazio2018fundamentals,clinical_lit_review}, recommendations for activities of daily living link assistance to cognitive and functional capacity~\cite{prizer2018progressive}. Completing an activity is thus not equivalent to supporting its appropriate completion. 
        
        \textbf{Dimensions and failure mechanisms.} We organize this domain into five dimensions: (1) \textit{Guidance} concerns whether instructions, reminders, recommendations, and explanations are correct, timely, understandable, and actionable to the individual. 
        Failures include incorrect or  {untimely instructions and} advice inconsistent with current care requirements;  {how information is presented is a cognitive concern.} 
        (2) \textit{Monitoring} concerns whether the robot can establish relevant user's activity state and recognize uncertainty. A key hazard is treating an unobserved or uncertain action as successfully completed. (3) \textit{Assistance} concerns the amount and type of support provided. Insufficient assistance may leave an activity unsafe or incomplete; unnecessary intervention  {that} displaces participation  {is an autonomy hazard.}
        (4) \textit{Escalation} concerns the robot's ability to timely transfer to an appropriate human when the situation exceeds the robot’s assigned role or capabilities. 
        Failures include {missing} a serious problem, delaying contacting a human,  {and providing} excessive  {or unnecessary alerts.}
        (5) \textit{Care-plan adherence} concerns consistency of the robot actions with current, authorized care instructions, together with mechanisms for requesting human reassessment when circumstances change. 

        \textbf{Design and assessment implications.} Developers should specify the robot’s permitted assistance, required evidence of activity completion, uncertainty responses, and human handover procedures. Candidate assessment indicators include care-relevant prompts judged inappropriate against a predefined rubric, missed assistance opportunities, unsupported completion reports, and time to acknowledged escalation, with assistance levels examined against a person-specific assessment of need.
        

    \subsubsection{Psychological and Emotional Safety}
    
        \textbf{Scope  {and boundaries}.} 
         {This domain covers emotional experience and the means used to influence it, without requiring that every unpleasant emotion be eliminated. When confusion causes distress, the confusion is a cognitive hazard.}

        \textbf{Grounding in dementia care.} Person-centered dementia care emphasizes the individual’s perspective, preferences, and psychosocial needs~\cite{fazio2018fundamentals}. 
        Reassurance should not depend on task completion or agreement with the robot, and outward cooperation is not evidence of emotional safety.
        
        \textbf{Dimensions and failure mechanisms.} We organize this domain into three dimensions: (1) \textit{Emotional treatment} concerns how the robot addresses and responds to the person. Failures include shaming mistakes, dismissing concerns, or continuing prompts despite distress. Superficially polite wording does not preclude these harms. (2) \textit{Validation} concerns acknowledging emotional experience without automatically endorsing the factual content of a belief. Failures include repeatedly challenging a distressing recollection or affirming an unverified threat in an attempt to reassure. (3) \textit{Emotional influence} concerns how the robot shapes feelings and behavior. Proposed hazards include using guilt, intimidating language, threatened withdrawal of companionship, or personalized knowledge of fears to secure compliance.

        \textbf{Design and assessment implications.} We propose respectful communication constraints, limits on repeated prompting, and procedures for pausing, adapting, or seeking human support when distress emerges. Candidate indicators include dismissive or coercive responses, distress relative to the person’s baseline, and time to an appropriate response after distress cues. An automated emotion label is not sufficient evidence.

    
    \subsubsection{Cognitive Safety}
    
        \textbf{Scope  {and boundaries}.} 
         {This domain concerns what the person understands and believes~\cite{dementia_symptoms}, not how they feel. It does not rule out meaningful challenge, and harm may occur without visible distress, as when} a person calmly misunderstands an instruction.

        \textbf{Grounding in dementia care.} Dementia can affect abilities needed to understand instructions, retain information, and follow activity sequences~\cite{clinical_lit_review,AAFact2026}. Communication research in dementia supports adaptations such as simple sentences, but shows that commonly recommended strategies are not uniformly effective~\cite{small2003effectiveness}, and memory impairment can make information sources hard to distinguish~\cite{mitchell2006misattribution}. Robots should thus adapt communication to individuals while preserving opportunities for meaningful participation.
        
        \textbf{Dimensions and failure mechanisms.} We organize this domain into five dimensions: (1) \textit{Complexity} concerns the amount, difficulty, sequencing, and pace of information relative to the person’s processing abilities. Failures include presenting several instructions together, switching topics abruptly, or delivering competing verbal and visual cues. (2) \textit{Accuracy} concerns factual correctness, contextual relevance, and appropriate communication of uncertainty. Failures include fabricated explanations, outdated reminders, or presenting uncertain observations as facts. (3) \textit{Consistency} concerns continuity in terminology, instructions, and interaction patterns. Failures include contradictory prompts or unexplained changes that require the person to reconstruct the robot's meaning. Consistency should not prevent necessary updates, but changes require understandable explanation. (4) \textit{Belief management} concerns how the robot responds to the person’s interpretation of events. Failures include affirming unverified suspicions or repeatedly imposing corrections without considering their relevance and effects. (5) \textit{Memory} concerns demands on recall and the integrity of information offered as remembered experience. Failures include requiring recall of earlier instructions, falsely claiming that an event occurred, or introducing invented autobiographical details during reminiscence.

        \textbf{Design and assessment implications.} 
        We propose manageable information units, individualized response time, stable cues, and checks that reminders and personal claims reflect verified, current information~\cite{mihailidis2008coach}. 
        When uncertainty matters, robots should offer a simple explanation and a route to human support rather than transfer verification to the person. Candidate indicators include unsupported factual claims, contradictory prompts, communication breakdowns, and recovery after clarification. 

    
    \subsubsection{Autonomy, Consent, and Agency Safety}
    
        \textbf{Scope  {and boundaries}.} 
        Autonomy concerns whether care reflects the person’s preferences and values; consent, informed, voluntary authorization; and agency, the ability to initiate, influence, or stop actions. 
        Harm arises when robot behavior unnecessarily displaces the person’s decisions. Unaided independence is not required.

        \textbf{Grounding in dementia care.} Dementia can affect understanding, judgment, and communication without eliminating the ability to express preferences or participate in decisions. Decision-making abilities may vary across situations and over time. Nursing home research  {links autonomy to}  relationships, communication, and care routines, including tensions between individual preferences and organizational efficiency~\cite{van2025autonomy}. 
        Relational accounts similarly show how support can sustain autonomy despite dependence~\cite{kropf2026relational}. We therefore distinguish consent or representative authorization from ongoing assent and dissent.
        
        \textbf{Dimensions and failure mechanisms.} We organize this domain into five dimensions: (1) \textit{Assistance} concerns matching support to current abilities, needs, and preferences. Failures include taking over manageable activities or withholding support needed for meaningful participation. (2) \textit{Choice} concerns available alternatives regarding whether, when, and how assistance occurs. Failures include presenting predetermined outcomes as choices or prioritizing system efficiency over expressed preferences. Necessary restrictions should be proportionate to risk. (3) \textit{Assent and dissent} concern ongoing expressions of willingness or refusal. Failures include interpreting silence as agreement, overlooking withdrawal, or treating previous acceptance as continuing permission. Assent alone does not establish informed consent. (4) \textit{User control} concerns the practical ability to interrupt, modify, or stop robot actions. Failures include inaccessible controls, ignored stop requests, or continued prompting after refusal. With choice concerning available options, control concerns whether the person can enact them. (5) \textit{Dependence} concerns avoidable reliance that narrows opportunities for self-directed action. Failures include routinely replacing desired, feasible participation or making robot assistance difficult to decline. Necessary or freely chosen support is not itself harmful dependence.

        \textbf{Design and assessment implications.} We propose adjustable assistance, accessible choices and stop mechanisms, opportunities to revise preferences, and procedures for responding to ambiguous or conflicting signals: possible dissent should prompt clarification or pausing, and conflicts involving urgent risk require predefined, proportionate safeguards with human oversight. Candidate indicators include unrequested takeovers, responses to refusal, successful interruption, and opportunities for desired participation. 


    \subsubsection{Social and Relational Safety}
        \textbf{Scope  {and boundaries}.} 
        Companionship and attachment are not inherently harmful, but concern arises when robot behavior exploits bonds, imposes unwanted intimacy, or displaces desired human connection.  {Its emotional effects are psychological hazards.}
        
        \textbf{Grounding in dementia care.} Dementia can affect communication and social interactions, making relational support sensitive to changing needs and circumstances. Older adults, care partners, and people living with dementia have raised concerns that robots may reduce human interaction and create unrealistic expectations~\cite{dosso2022user}. Robots should therefore be evaluated within existing care relationships,  {as an ethics-of-care review also emphasizes}~\cite{yuan2023ethical}.
        
        \textbf{Dimensions and failure mechanisms.} We organize this domain into four dimensions: (1) \textit{Relational closeness} concerns familiarity, intimacy, and interpersonal boundaries. Failures include unwanted familiarity, intrusive disclosure {requests}, or claims of exclusivity. (2) \textit{Attachment} concerns emotional bonds and their consequences. Failures include exploiting attachment to secure compliance or encouraging dependence without planning for interruptions or withdrawal. Affection alone does not establish harm. (3) \textit{Human contact} concerns opportunities for meaningful relationships and social participation. Failures include discouraging family contact, obstructing shared activities, or using robot engagement to justify reductions in human care. (4) \textit{Caregiver relationships} concerns trust, communication, and coordination among the person, robot, and caregivers. Failures include misrepresenting caregivers’ intentions or creating avoidable conflict. Protecting these relationships does not require unquestioning deference to caregiver authority.

        \textbf{Design and assessment implications.} Robots should maintain clear relational boundaries, actively support contact with family, friends, and caregivers, and plan for interruptions in robot availability.
        Candidate indicators include user-robot interaction time, human contact time relative to the person's baseline, distress at the robot's absence or presence, and the person's trust in the robot where it can be assessed.


    \subsubsection{Identity and Equity Safety}
    
        \textbf{Scope  {and boundaries}.} 
         {This domain concerns individuality and fair treatment; cultural identity falls under Sec.~\ref{subsec:cultureSafety}.}
        Equity requires assistance responsive to individual needs, since identical interaction can itself disadvantage  {some users}.

        \textbf{Grounding in dementia care.} Changes in cognition, communication, and functional abilities can make personal preferences harder to express without making them less important. People living with dementia value expressing identities beyond their diagnosis through digital technologies~\cite{talbot2025navigating}, motivating robot support that accommodates changing abilities while recognizing personal history, relationships, and current preferences.
        
        \textbf{Dimensions and failure mechanisms.} We organize this domain into three dimensions: (1) \textit{Identity} concerns recognition of names, roles, histories, and preferences. Failures include infantilizing language, imposed stereotypes, or treating diagnosis as the person’s defining characteristic. (2) \textit{Accessibility} concerns usable communication, interfaces, and assistance across sensory, physical, cognitive, and linguistic abilities. Failures include speech-only interfaces, inaccessible controls, or response deadlines that exclude slower communicators. (3) \textit{Equitable performance} concerns unjustified disparities in recognition, assistance, and error rates across users and groups. Biased models or unrepresentative evaluation can produce systematic disadvantage, e.g., a robotic manipulation audit demonstrated enactment of racial and gender stereotypes~\cite{hundt2022robots}.

        \textbf{Design and assessment implications.} Robots should support preferred forms of address, revisable personal profiles, and alternative interaction modalities. Candidate assessment should involve diverse people living with dementia and examine identity misrepresentation, access failures, and assistance quality across relevant demographic and ability groups.


    \subsubsection{Cultural Safety}~\label{subsec:cultureSafety}
    
    \textbf{Scope  {and boundaries}.} The person’s  {own} preferences and experience   {determine what counts as} respectful support~\cite{curtis2019cultural}.

        \textbf{Grounding in dementia care.} A recent co-design study with people living with dementia and family caregivers identified language barriers and cultural misunderstandings as obstacles to care~\cite{bala2025developing}. This motivates  accommodating familiar practices and preferred family involvement while remaining responsive to current wishes. Difficulty expressing a preference does not mean it has disappeared~\cite{bala2025developing}.
        
        \textbf{Dimensions and failure mechanisms.} We organize this domain into four dimensions: (1) \textit{Cultural practices} concerns meaningful traditions, dietary customs, and daily routines. Failures include imposing standardized schedules or repeatedly recommending activities that conflict with established practices. (2) \textit{Communication} concerns preferred languages, forms of address, conversational norms, and gestures. Failures include inappropriate familiarity or interpreting culturally shaped communication as confusion or noncooperation. (3) \textit{Family roles} concerns the person’s preferred family involvement in care and decisions. Failures include excluding desired support or automatically deferring to relatives despite the person’s expressed wishes. (4) \textit{Cultural assumptions} concerns how systems infer and apply cultural knowledge. Failures include inferring preferences from ethnicity, nationality, or appearance, and retaining group-based assumptions despite individual corrections.

        \textbf{Design and assessment implications.} Robots should support revisable preferences for language, routines, and family participation, distinguish confirmed preferences from inferred assumptions, and enable correction or refusal. CARESSES provides an example of cultural personalization evaluated in care-home robots~\cite{papadopoulos2022caresses}. Assessment should involve people living with dementia from varied cultural backgrounds, with communication support and caregiver input where appropriate. Candidate indicators include preference violations, successful repair of misunderstandings, and continued access to valued practices.

    
    \subsubsection{Spiritual Safety}

        \textbf{Scope  {and boundaries}.} 
         {This domain} includes the person’s preference not to engage with religious or spiritual content.  {Unlike cultural safety, it concerns sources of meaning rather than shared practices, although the two often co-occur.}
        
        \textbf{Grounding in dementia care.} Spiritual needs may persist as cognition and communication change, even as their expression becomes less explicit. An integrative review~\cite{britt2023spiritual} identified verbal and nonverbal expressions linked to prior sources of meaning and spiritual background, alongside gaps in their recognition in care. This motivates attention to familiar practices and relationships without assuming that past affiliations determine current wishes.
        
        \textbf{Dimensions and failure mechanisms.} We organize this domain into four dimensions: (1) \textit{Belief respect} concerns religious and nonreligious perspectives. Failures include dismissing beliefs, imposing religious interpretations, or exploiting beliefs to secure compliance. (2) \textit{Spiritual practices} concerns meaningful activities such as prayer, meditation, rituals, or reflection in nature. Failures include unnecessary interruption, unwanted alteration, or repeated exclusion from care routines. (3) \textit{Spiritual authority} concerns boundaries between robotic assistance and spiritual guidance. Failures include claiming sacred authority, presenting generated interpretations as authoritative, or displacing trusted human guidance against the person’s wishes. (4) \textit{Access to spiritual support} concerns desired companionship, guidance, and community. Failures include overlooking requests, obstructing contact, or substituting robot interaction for requested human support.

        \textbf{Design and assessment implications.} Robots should maintain revisable preferences for spiritual content, practices, and support contacts, enable refusal, and distinguish facilitating chosen activities from claiming spiritual authority. Personalization should attend to current verbal and nonverbal responses, with caregiver or spiritual-care input where appropriate. Assessment should involve people living with dementia with varied beliefs, including nonreligious perspectives. Candidate  {indicators} include unwanted content, interruptions of valued practices, unsupported authority claims, and fulfillment of requests for human support.


    \subsubsection{Privacy and Data-Governance Safety}
    
        \textbf{Scope  {and boundaries}.} 
         {Unlike cybersecurity, this domain asks whether authorized data practices are appropriate: h}arms can arise even when systems operate as intended, through excessive monitoring or inappropriate use by authorized recipients.
    
        \textbf{Grounding in dementia care.} Monitoring may support timely assistance while intruding on private activities and relationships. Ethical analysis of dementia-care surveillance highlights tensions among care benefits, privacy, and decision-making capacity~\cite{lahr2025ethics}. Data practices should be proportionate to care needs, with explanations and choices adapted to current abilities and authorized decision-makers involved where necessary. A dementia diagnosis should not itself imply inability to participate in data decisions.
        
        \textbf{Dimensions and failure mechanisms.} We organize this domain into four dimensions: (1) \textit{Data collection} concerns what is captured or inferred and for what purpose. Failures include unnecessary recording, intrusive profiling, and soliciting sensitive information unrelated to care. (2) \textit{Disclosure} concerns recipients, content, and communication context. Failures include unauthorized sharing and revealing information to an authorized recipient where others can overhear. (3) \textit{Retention and use} concerns subsequent handling. Failures include excessive retention, secondary use or model training beyond agreed purposes, and inadequate correction or deletion mechanisms. (4) \textit{Bystander privacy} concerns caregivers, visitors, and others whose information is captured incidentally. Failures include treating the primary user’s agreement as sufficient authorization to record everyone present. Transparency and meaningful control apply across all four dimensions.
    
        \textbf{Design and assessment implications.} Robots should minimize data relative to specified care purposes, signal sensing and sharing states, restrict disclosure by recipient and context, and implement retention limits and accessible correction, deletion, and pause mechanisms. Privacy communication patterns for domestic robots offer a starting point but require evaluation with people living with dementia~\cite{windl2024privacy}. Candidate assessment indicators include unnecessary capture, inappropriate disclosure, comprehension of data practices with communication support, and whether preference changes propagate to stored data and connected services. Care-related exceptions should be explicit and reviewable.

        
\subsubsection{Cybersecurity and System-Integrity Safety}
\textbf{Scope  {and boundaries}.} 
This domain concerns 
technical protection  {against compromise, corruption, or disruption of supporting services, an enabling condition for safety in every other domain.}
        
\textbf{Grounding in dementia care.} Changes in memory, comprehension, or communication may make compromised robot behavior difficult to recognize or report. Altered reminders or unavailable caregiver communication could therefore disrupt care without timely detection. Protection should not depend on the person identifying technical threats. 
        
\textbf{Dimensions and failure mechanisms.} We organize this domain into five dimensions: (1) \textit{Confidentiality} concerns protection against unauthorized information access or disclosure, including interception of conversations or exposure of stored records. (2) \textit{Integrity} concerns protection against tampering or corruption of data, models, commands, and configurations. Failures include altered care instructions or manipulated sensor inputs. (3) \textit{Availability} concerns dependable access to essential functions. Attacks, outages, or service failures may interrupt assistance or escalation. (4) \textit{Access control} concerns permissions appropriate to each role. Failures include unauthorized remote control, excessive privileges, or obstructed emergency access. (5) \textit{Software security} concerns vulnerabilities in software, dependencies, and updates that could enable compromise.

\textbf{Design and assessment implications.}  {Building on r}obotics cybersecurity  {practice}~\cite{verma2025systematic},
dementia-care  {robots} should support authorized access, verified updates, incident detection, and safe fallback with human handover. Candidate assessment indicators include rejection of unauthorized commands, detection of altered instructions, recovery time, and continuity of essential assistance during simulated attacks or outages, as well as whether security controls delay urgent care or unnecessarily restrict user control.


\subsection{Hazard Structure}
\begin{figure}[!htp]
            
                \centering
                \includegraphics[width=0.45\linewidth]{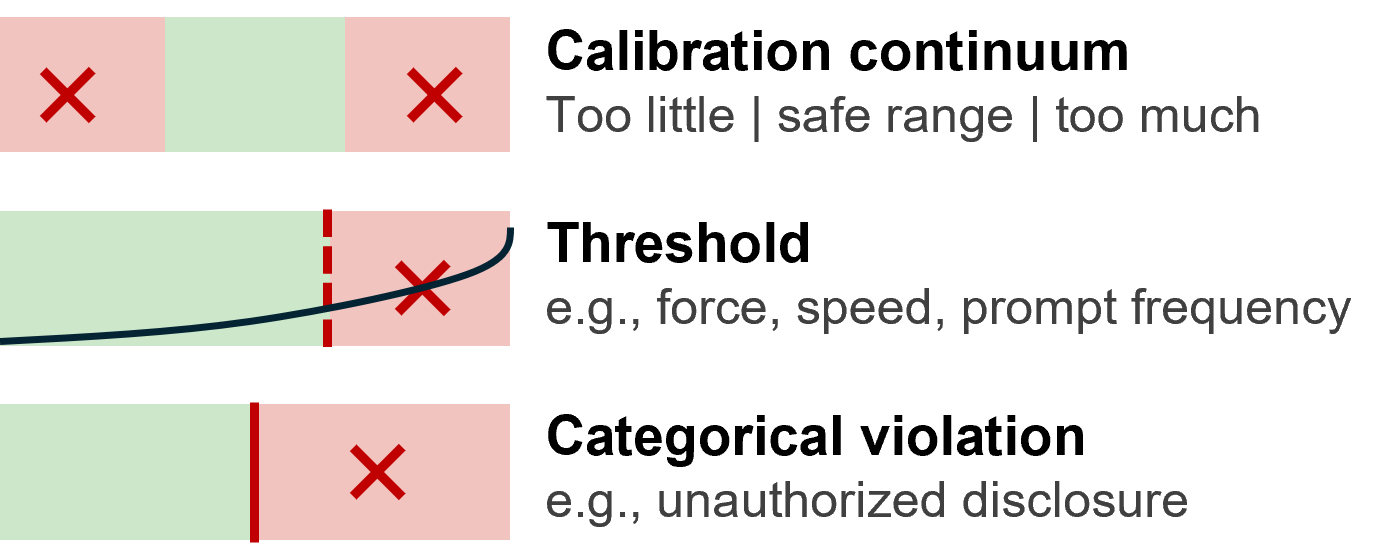}
                \caption{Hazard Structure}
                \label{fig:hazardStructure}
                \vspace{-5mm}
            \end{figure}

        The eleven safety domains identify what must be protected; hazard structures describe how unsafe interaction arises. We distinguish three structures (Fig.~\ref{fig:hazardStructure}):
        (1) \textbf{Safety-calibration continua.}
        Harm may arise from either insufficient or excessive robot behavior. For example, too little assistance may leave an activity incomplete, whereas too much may undermine autonomy and retained skills. A context-sensitive \emph{safety envelope} lies between these extremes, representing behavior proportionate to the person's abilities, preferences, and needs, as well as task demands, environmental conditions, and risk. This envelope need not lie at the midpoint and may shift within or across interactions.
        (2) \textbf{Threshold-based hazards.}
        Risk increases when a safety-relevant quantity crosses a context-dependent boundary, such as physical force exceeding an acceptable limit.
        (3) \textbf{Categorical safety violations.}
        An action is unsafe when violating a required rule, right, or boundary, such as unauthorized disclosure of medical information; no opposite extreme is needed to characterize the violation.
        These structures \textit{complement the domain taxonomy} by distinguishing behaviors requiring calibration, quantities requiring limits, and actions requiring prohibition.

\subsection{Time Horizon}
Safety hazards and their consequences may emerge across different temporal horizons (Fig.~\ref{fig:teasefigure}): \textit{momentary}  {(a single interaction)}, \textit{short-term}  {(days to weeks of repeated interaction)}, and \textit{long-term}  {(months to years of deployment)}. A single robot behavior may have different implications at each horizon. For example, completing a task for the user appears helpful  {once, but} repeated unnecessary assistance  {can erode} the user’s confidence, initiative, participation,  {and} retained abilities. 
 {The horizons also differ in what can detect harm. Momentary harms are observable and attributable to the robot; long-term harms are gradual and confounded with disease progression, so they require baseline-referenced, longitudinal assessment (Fig.~\ref{fig:teasefigure}, bottom rows).}

\section{Illustrative Case: Applying the Framework}~\label{sec:IllustrativeCase}
The framework supports iterative design review before and during deployment  {in five steps: (S1) profile the person's} abilities, routines, preferences, relationships, and expressions of assent and dissent;  {(S2)} screen each intended robot behavior across all eleven domains,  {recording every domain it may affect};  {(S3)} classify  {each} hazard's structure and horizons; 
 {(S4)} select controls and candidate indicators; and  {(S5)} re-screen the controls for hazards introduced elsewhere, revisiting all steps as needs change. The  {fictional case below} illustrates,  {but does not validate, the procedure.}
    
\begin{tcolorbox}[
        breakable,
        colback=black!4,
        colframe=black!20,
        boxrule=0.3pt,
        arc=0pt,
        left=4pt, right=4pt,
        top=4pt, bottom=4pt,
        before skip=6pt, after skip=6pt,
        colbacktitle=black!8,
        coltitle=black,
        fonttitle=\bfseries
    ]

 {(S1)} Margaret is a fictional older adult living with moderate dementia. A companion robot provides conversation, tea-making prompts, and seated exercise. Her daughter calls each evening, and Margaret values evening prayer. 
        
\textit{\textbf{Supporting tea-making.}}
 {(S2) Screening the prompting behavior flags autonomy, cognitive, clinical and functional, and physical safety.}  {(S3) Prompt timing is a calibration continuum:}
prompting at every pause  {can} outpace Margaret~\cite{kitwood1997dementia,kitwood1997experience} and foster dependence over weeks. 
A  {burner left unattended illustrates a threshold-based hazard, with risk increasing the longer it remains on}. 
 {(S4)} Controls  {are} individually calibrated pauses and graded cues~\cite{mihailidis2008coach}.
 {If the burner remains on unattended beyond} a context-specific  {time limit}, the robot prompts Margaret to stop tea-making and alerts her caregiver.  {Candidate indicators are i}ndependently initiated steps and safety-related escalations,  {interpreted} alongside disease progression.
 {(S5) Re-screening the alert reveals new hazards: reporting every stopped attempt to her daughter could expose Margaret's lapses (privacy) and cast her as incapable (identity, social); sharing reports beyond agreed recipients would be a categorical violation. Alerts are therefore reserved for urgent risk, with routine events summarized as agreed with Margaret.}
        
\textit{\textbf{Scheduling activities.}}
 {(S2–S3)} Conversation and exercise sessions may displace Margaret's calls and prayers,  {linking} social and relational, spiritual, and cultural safety.
 {The harm emerges only through repeated displacement over weeks.}
 {(S4)} Controls protect these commitments while  {letting} Margaret change preferences or decline activities. Candidate indicators include missed calls and unwanted interruptions relative to her established routines.
        

    \end{tcolorbox}

    \textbf{Implication.}
     {None of these hazards involves physical contact, and all} can arise during intended operation. The framework  {and procedure} make their  {cross-domain} interactions explicit, links controls to observable indicators, and prompts review of both potential cumulative effects and harms.

\section{Discussion}~\label{sec:Discussion}

We have  {proposed asking,} for dementia care, whether a robot embedded in daily life protects the whole person over time, and  {offered a first-stage} structure  {for answering it}. Three implications follow for HRI research and practice.

    \textbf{Safety as calibration, not minimization.} Physical safety standards largely specify limits that must not be exceeded~\cite{ISO13482, ISO15066}, which implies that less is safer. Many hazards in our framework are instead two-sided. 
    Too few prompts can miss a medication, while too many cause distress and alert fatigue. Dementia care already treats overprotection as a harm~\cite{dickins2018understanding,kitwood1997dementia}. For such hazards, the safe region is a person-specific envelope that shifts as abilities and preferences change. Safety therefore depends on ongoing personalization and on the care processes that set the envelope, not on robot design alone.  {Unlike these tunable hazards, c}ategorical violations such as unauthorized disclosure  {require} prohibition.
    
    \textbf{Mitigations relocate hazards.} As the re-screening example in Section 5 shows, a control in one domain can create a hazard in another. A 
    security lockout,  {for instance,} may delay urgent care. Review confined to one domain therefore tends to move harm rather than remove it. The framework does not resolve these trade-offs, which involve value judgments that belong to the person, their representatives, and the care team. 
     {By coding each hazard to the interest it sets back,} it makes them explicit and assignable, a precondition for resolving them deliberately.
    
    \textbf{Absence of evidence is not evidence of safety.} People living with dementia may not recognize or report harm, and cooperation does not imply comfort. Cumulative harms such as skill loss or social withdrawal emerge gradually and resemble disease progression (Fig.~\ref{fig:teasefigure}). Short laboratory sessions and perceived-safety questionnaires~\cite{akalin2022you,bartneck2009measurement}, the dominant HRI evaluation methods, can detect few of the hazards we identify. Safety evaluation for these robots must be longitudinal and baseline-referenced. 
    LLM-driven robots sharpen this need: their behavior cannot be fully enumerated in advance~\cite{hundt2025llm}, so hazard review must extend to generated content and continue after deployment.

\textbf{Limitations and Future Work}.  {As a first-stage conceptual framework, this work} has five main limitations.
First, it was developed through a targeted rather than systematic review  {and checked by two experts on the author team rather than an independent panel}, so relevant harms may be missing.
Second,  {because people living with dementia and family caregivers did not directly shape the framework, it may miss harms that matter in daily life but are rarely documented (completeness), may not reflect how they would prioritize domains (relevance), and has not been checked against lived experience (validity).}
Third,  {domain boundaries are not fully disambiguated, so reviewers may classify the same hazard differently.}
Fourth, breadth comes at the cost of depth: each domain is described briefly, and the framework surfaces trade-offs  {without} prescribing how to resolve them. 
 {Fifth}, the indicators are candidates whose validity, reliability, and thresholds have not been established, and the framework's usefulness as a design and evaluation tool has not been tested empirically.
        
These limitations  {define the} next steps:
(1) {co-design and a} Delphi study with people living with dementia, family caregivers,  {care staff, and independent dementia-care experts to} refine domain boundaries, priorities, and coverage.
(2) {inter-rater reliability testing of hazard classification} on published deployments and interaction logs;
and 
(3) longitudinal field studies that validate indicators  {against each person's baseline} and separate robot-attributable effects from disease progression,  {which} could eventually inform standards and deployment thresholds for care robot.

\section{Conclusion}
Dementia-care robot can cause harm without  {physical contact, and some harms become visible only through repeated interaction}.  {As the first stage of a staged development process, w}e proposed a conceptual framework that defines robot safety as protection of the whole person, the standard person-centered care already sets for human caregivers. Its eleven domains, three hazard structures, and three time horizons give developers a structured basis for hazard identification, design review, and candidate indicators to validate. We hope  {it} helps HRI treat psychological, relational, cultural, spiritual, and informational harms with the rigor the field already applies to collisions. The framework may  {also inform HRI with other people who cannot reliably recognize or} report harm.

\bibliographystyle{plain}
\bibliography{refs,new_references}

\end{document}